\documentclass[11pt]{article}
\usepackage[final]{acl}
\usepackage{times}
\usepackage{latexsym}
\usepackage[T1]{fontenc}
\usepackage[utf8]{inputenc}
\usepackage{microtype}
\usepackage{inconsolata}
\usepackage{amsmath,booktabs,graphicx,xcolor}
\title{SLIM-Q: Empirical Analysis of Tied-Embedding Compression,\\Vocabulary Pruning, and Asymmetric Quantization for Edge SLMs}

\author{Wei Zhang \\ Independent Researcher\thanks{Alumnus of Nanjing University of Posts and Telecommunications (NJUPT). This work was conducted independently after graduation.}}

\begin{document}
\maketitle

\begin{abstract}
Deploying small language models (SLMs, 0.8B--8B-A1B) on mobile devices for local tool calling and question answering is limited by LPDDR5 memory bandwidth, tight storage/RAM budgets, and uneven CPU/GPU kernel coverage. Extreme ternary (\texttt{TQ2\_0}) and 1-bit (\texttt{Q1\_0}) formats work on 35B-class MoEs, yet our tests show they fail on 0.8B--2B dense models and narrow-expert MoEs (\texttt{Ling-3.0-tiny}). An audit of \texttt{llama.cpp} (\texttt{b12774}) points to a second constraint: ARM64 online \texttt{CPU\_REPACK} accelerates 4-bit formats (\texttt{Q4\_0}, \texttt{Q4\_K}), whereas \texttt{Q2\_K} and \texttt{TQ2\_0} have no ARM64 repack kernels, creating a decode-versus-prefill split. We present \textbf{SLIM-Q}, an empirical study pairing tied-embedding compression (\texttt{Q6\_K} $\to$ \texttt{Q4\_K}) and script-scoped zero-dequantization BPE-closure vocabulary pruning with optional architecture- and role-asymmetric quantization (keeping full-attention blocks, boundary layers, and \texttt{ffn\_down} projections in repackable \texttt{Q4\_0}/\texttt{Q4\_K} while quantizing interior DeltaNet or MoE \texttt{gate}/\texttt{up} experts to \texttt{Q2\_K}). On a 200-case deterministic suite (100 tool-calling + 100 Q\&A), \textbf{SLIM-Q-4M} (tied-embedding requantization + vocabulary pruning on \texttt{Q4\_K\_M}, without per-layer mixed precision) reduces \texttt{Qwen3.5-2B} GGUF file size by 16.4\% (1020.7\,MiB) at 83.0\% accuracy with +18.5\% x86 CPU decode throughput (+17.4\% on Pixel~7~Pro, -4.8\% wall time); \textbf{SLIM-Q-24R} provides a sub-900\,MiB file-size tier (-32.9\%, 820.0\,MiB) at 80.0\% accuracy and +30.6\% Pixel~7~Pro decode speed in the 10-case end-to-end check, while the controlled $r\!=\!3$ Pixel~7~Pro sweep shows a prefill penalty (59.20 vs.\ 97.67\,t/s at stock repack, raised to 70.66\,t/s by our custom NEON \texttt{q2\_K\_8x8} kernel). Orthogonal pruning of \texttt{IQ4\_XS} reaches 72.5\% \texttt{BFCL-200} / 46.3\% \texttt{MMLU-300} at 982.0\,MiB, making pruning the transferable component. On controlled BF16/F16-origin public benchmarks (full 602--603-chunk \texttt{WikiText-2} with tokenizer-invariant bits-per-byte [BPB], \texttt{BFCL-200}, and \texttt{MMLU-300}), \texttt{ZH+EN} BPE-closure pruning is near-lossless (\textbf{0/500} discordant items on \textbf{SLIM-Q-4M}, \textbf{1/500} on \textbf{SLIM-Q-24R}, $\le$+0.0011\,BPB drift) while cutting full-corpus GPU wall time by \textbf{19.2\%--21.2\%}. On public tasks, composing our orthogonal -200.8\,MiB \texttt{embd\_q4\_K}+\texttt{zhen} recipe with uniform/codebook quantization outperforms \textbf{SLIM-Q-4M} (1060.9\,MiB, 47.0\% \texttt{BFCL-200}, 40.7\% \texttt{MMLU-300}, winning only on BPB) at $\sim$80\,MiB smaller file size: pruned \texttt{IQ4\_XS} (982.0\,MiB, 0.8715\,BPB) reaches 72.5\% \texttt{BFCL-200} and 46.3\% \texttt{MMLU-300} (vs.\ 3.7\,GiB \texttt{F16} 70.5\%/38.7\%), and ARM64-repackable pruned \texttt{Q4\_0} (980.9\,MiB) reaches 63.0\% \texttt{BFCL-200} and 44.0\% \texttt{MMLU-300}. At the sub-900\,MiB boundary ($\sim$850\,MiB), \textbf{SLIM-Q-24R} (852.1\,MiB) beats size-matched pruned \texttt{IQ3\_M} (844.8\,MiB) on \texttt{BFCL-200} (50.5\% vs.\ 39.5\%, McNemar $p=0.0071$) while trailing sharply on \texttt{MMLU-300} (25.0\% vs.\ 39.3\%, $p=7.5\times 10^{-5}$).
\end{abstract}

\section{Introduction}

On-device mobile agents need small language models (SLMs) to emit structured JSON tool calls, track multi-turn slots, and answer local queries under tight memory caps ($<$1\,GiB for background workers) and LPDDR5 bandwidth limits~\citep{flashllm}. Post-training quantization (PTQ) methods such as GPTQ~\citep{gptq}, SmoothQuant~\citep{smoothquant}, AWQ~\citep{awq}, and SpinQuant~\citep{spinquant} give strong uniform 4-bit baselines, and ternary or 1-bit formats~\citep{bitnet,qmoe} perform well on large over-parameterized models, but compact SLMs degrade quickly under uniform sub-3-bit compression. In standard \texttt{Q4\_K\_M} GGUF releases, two structural costs dominate mobile size and latency:
\begin{enumerate}\setlength{\itemsep}{2pt}
    \item \textbf{Oversized Multilingual Tied Embeddings:} Modern SLMs such as \texttt{Qwen3.5-2B} and \texttt{Qwen3.5-0.8B}~\citep{qwen35} ship with a 248,320-token BPE~\citep{bpe} vocabulary tied between \texttt{token\_embd.weight} and \texttt{lm\_head}. Stored at \texttt{Q6\_K}, this single matrix consumes 398\,MiB in \texttt{2B} (33\% of the model) and 199\,MiB in \texttt{0.8B} (39\% of the model), and is multiplied on every generated token. Prior vocabulary trimming work~\citep{vocabtrim} typically requires retraining or embedding re-initialization, whereas raw quantized GGUF slicing demands strict BPE merge-closure preservation.
    \item \textbf{Uniform Precision vs.\ Mobile Kernel Asymmetry:} Treating all Transformer blocks uniformly ignores both architectural sensitivity (e.g., Gated DeltaNet~\citep{gateddeltanet} vs.\ Full Attention in \texttt{Qwen3.5}, or \texttt{ffn\_gate/up} vs.\ \texttt{ffn\_down} in MoEs) and hardware kernel availability on Android ARM64 CPUs~\citep{llamacpp,kleidiai}.
\end{enumerate}

We study these bottlenecks across six compact model families (\texttt{Qwen3.5-2B}, \texttt{Qwen3.5-0.8B}, a fine-tuned 0.8B causal-LM classifier denoted \texttt{Router-0.8B}, \texttt{LFM3-1.7B}~\citep{lfm}, \texttt{LFM2.5-8B-A1B}, and \texttt{Ling-3.0-tiny}~\citep{ling3}) and validate real-device execution on a Google Pixel~7~Pro.

\section{Related Work}
\paragraph{Post-Training \& Mixed-Precision Quantization.}
Hessian- and activation-aware PTQ methods---GPTQ~\citep{gptq}, SmoothQuant~\citep{smoothquant}, AWQ~\citep{awq}, and learned-rotation SpinQuant~\citep{spinquant}---achieve near-lossless 4-bit compression on 7B--70B Transformers, while extreme 1--2-bit schemes such as BitNet~b1.58~\citep{bitnet} and QMoE~\citep{qmoe} rely on QAT or wide over-parameterized experts. In contrast, compact 0.8B--2B hybrid models (combining Gated DeltaNet~\citep{gateddeltanet} with full attention) and narrow-expert MoEs (\texttt{Ling-3.0-tiny}) exhibit sharp per-layer and per-projection quantization cliffs that uniform sub-3-bit recipes cannot survive.
\paragraph{On-Device Kernels \& Vocabulary Trimming.}
Mobile LLM runtimes such as LLM in a Flash~\citep{flashllm}, \texttt{llama.cpp}~\citep{llamacpp}, Arm KleidiAI~\citep{kleidiai}, and \texttt{ik\_llama.cpp}~\citep{ikllamacpp} optimize memory-bound execution via interleaved SIMD tile repacking, yet repack support is uneven across bit-widths on ARM64. Orthogonally, multilingual vocabulary trimming~\citep{vocabtrim} shrinks oversized embedding tables but typically assumes FP16 weight access or fine-tuning; \textbf{SLIM-Q} instead slices raw quantized GGUF byte rows directly under transitive BPE~\citep{bpe} merge closure with 256-row SIMD alignment, and composes cleanly with any block-quantization scheme.

\section{Hardware Kernel Audit: Upstream \texttt{llama.cpp} vs.\ \texttt{ik\_llama.cpp}}

Auditing \texttt{llama.cpp} (\texttt{b12774}) \texttt{ggml-cpu/repack.cpp}, \texttt{arch/arm/quants.c}, and \texttt{ggml-metal-device.cpp} shows a split in kernel support between Android CPU and iOS Metal backends:
\begin{itemize}\setlength{\itemsep}{2pt}
    \item \textbf{Android ARM64 \texttt{CPU\_REPACK}:} Online load-time repacking into cache-friendly interleaved tiles (\texttt{4x4} \texttt{dotprod}, \texttt{4x8} \texttt{i8mm}, \texttt{8x4}/\texttt{8x8}) is supported for \texttt{Q4\_0}, \texttt{IQ4\_NL}, \texttt{MXFP4}, \texttt{Q4\_K}, \texttt{Q5\_K}, \texttt{Q6\_K}, \texttt{Q8\_0}, and \texttt{Q1\_0}. However, \textbf{\texttt{TQ2\_0} and \texttt{Q2\_K} have no ARM64 \texttt{CPU\_REPACK} in upstream \texttt{llama.cpp}} (\texttt{Q2\_K} repack exists only for AVX512 and RISC-V).
    \item \textbf{iOS Metal GPU:} Native Metal kernels exist for \texttt{Q4\_0}, \texttt{Q4\_K}, \texttt{Q6\_K}, \texttt{Q2\_K}, and \texttt{TQ2\_0}.
    \item \textbf{\texttt{ik\_llama.cpp} \texttt{\_R4/\_R8} Interleaved Tile Repack:} In \texttt{ik\_llama.cpp}~\citep{ikllamacpp}, 2-bit and 3-bit formats (\texttt{Q2\_K\_R4}, \texttt{Q3\_K\_R4}, \texttt{IQ2\_K\_R4}) alongside \texttt{Q4\_0\_R8}/\texttt{Q4\_K\_R4} support offline interleaved tile repacking for fused SIMD execution without runtime unpacking buffers.
\end{itemize}

This audit explains our empirical observation: on upstream \texttt{llama.cpp}, replacing \texttt{Q4\_K} layers with \texttt{Q2\_K} accelerates memory-bound token generation (TG) by cutting memory traffic, but incurs a $\sim$15--31\% CPU prefill (PP) penalty due to un-repacked \texttt{Q2\_K} compute overhead. Anchoring sensitive layers at repackable \texttt{Q4\_0}/\texttt{Q4\_K} mitigates this penalty while preserving accuracy.

\section{Methodology: \textbf{SLIM-Q}}

\subsection{Architecture- and Role-Asymmetric Mixed Quantization}

\begin{figure*}[t]
\centering
\includegraphics[width=0.92\textwidth]{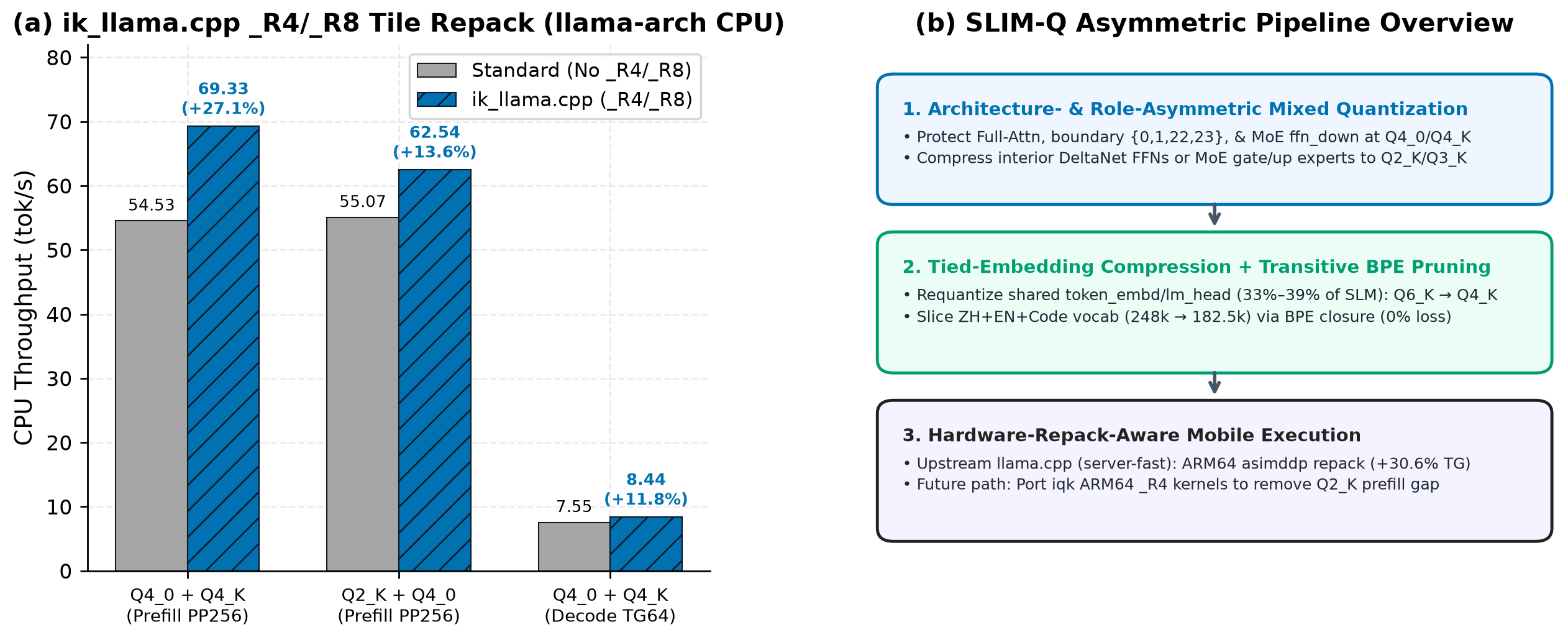}
\caption{\textbf{(a)} Prefill and decode gains from \texttt{ik\_llama.cpp} \texttt{\_R4/\_R8} offline tile repacking on compatible \texttt{llama}-architecture CPU weights (non-AVX2). \textbf{(b)} Overview of the three-stage \textbf{SLIM-Q} pipeline.}
\label{fig:pipeline}
\end{figure*}

All mixed-precision recipes use \texttt{llama-quantize --imatrix} while preserving norms (\texttt{F32}) and recurrent state weights (\texttt{ssm\_a}, \texttt{ssm\_dt}, \texttt{ssm\_conv1d}, \texttt{ssm\_alpha/beta}). As illustrated in Figure~\ref{fig:pipeline}, we evaluate three operating points:
\begin{enumerate}\setlength{\itemsep}{2pt}
    \item \textbf{High-Fidelity Tied-Embedding Tier (\texttt{SLIM-Q-4M}):} Keeps all Transformer block tensors at \texttt{Q4\_K\_M}, compresses only tied \texttt{token\_embd.weight} (\texttt{Q6\_K} $\to$ \texttt{Q4\_K}), and applies script-scoped BPE-closure pruning.
    \item \textbf{Hybrid-Attention Protection (\texttt{SLIM-Q-24R}):} In \texttt{Qwen3.5-2B} (24 layers; full attention at layers $\{3,7,11,15,19,23\}$, Gated DeltaNet elsewhere), keeps all 6 full-attention blocks, boundary layers $\{0,1,22,23\}$, and all attention/SSM projections at ARM64-repackable \texttt{Q4\_0}, compressing only interior DeltaNet FFNs ($\{2..21\} \setminus \{3,7,11,15,19\}$) to \texttt{Q2\_K}.
    \item \textbf{Tensor-Role Protection (\texttt{exps\_\allowbreak gu\_\allowbreak q2k\_\allowbreak d\_\allowbreak q4\_0}):} In \texttt{Ling-3.0-tiny} (24 layers, 128 experts + shared expert), \texttt{ffn\_down\_exps} projects directly into the residual stream and is far more sensitive than \texttt{ffn\_gate\_exps}/\texttt{ffn\_up\_exps}. Protecting all \texttt{ffn\_down\_exps}, shared experts, and attention at \texttt{Q4\_0} while compressing \texttt{gate/up} experts to \texttt{Q2\_K} outperforms layer-range slicing at equal footprint.
\end{enumerate}

\subsection{Script-Scoped Zero-Dequantization BPE-Closure Pruning}
Given a target script profile (\texttt{ZH+EN}, \texttt{ZH+EN Top-128k}, or \texttt{EN-only}), our pruning procedure (\texttt{prune\_vocab.py}, Algorithm~1) preserves: (1) all 256 single-byte fallback tokens and all control/non-normal tokens (\texttt{token\_type} $\neq 1$); (2) all single-character CJK/ASCII tokens; and (3) allowed multi-character BPE tokens (selected greedily by lowest token ID up to an optional soft budget $V_{\max}$). We then run a \textbf{transitive closure over BPE merge parents} so every kept token remains reachable via valid \texttt{tokenizer.ggml.merges} (including intermediate partial UTF-8 merges for CJK characters), pad the final cardinality to a multiple of 256 for SIMD alignment, remap special token IDs, and slice raw quantized byte rows of tied \texttt{token\_embd.weight} directly with \emph{zero dequantization} (for untied models, both \texttt{token\_embd.weight} and \texttt{output.weight} must be sliced identically). Because all 256 single-byte tokens remain intact, out-of-profile scripts remain decodable without \texttt{<unk>} failure, though they incur byte-fallback token inflation; near-lossless tokenization holds strictly for the target script profile (\texttt{ZH+EN}).

\begin{figure*}[t]\centering\fbox{\begin{minipage}{0.96\textwidth}
\small
\textbf{Algorithm 1: Script-Scoped Zero-Dequantization BPE-Closure Pruning (\texttt{prune\_vocab.py})}\\[2pt]
\hrule\vspace{3pt}
\textbf{Input:} Tied-embedding GGUF $\mathcal{M}$ with vocab $V$, merges $M$, target script predicate $\mathcal{P}_{\text{lang}}$, optional budget $V_{\max}$.\\
\textbf{Output:} Pruned GGUF $\mathcal{M}'$ with exact quantized row preservation and SIMD-aligned $|V'| \bmod 256 = 0$.\\[3pt]
1.\hspace{0.5em}\textbf{Seed set:} $S \leftarrow \{t \in V : \text{is\_byte\_fallback}(t) \lor \text{type}(t) \neq 1 \lor \text{is\_single\_char}(t, \mathcal{P}_{\text{lang}})\}$.\\
2.\hspace{0.5em}\textbf{Priority fill:} Scan remaining $t \in V \setminus S$ with $\mathcal{P}_{\text{lang}}(\text{decode}(t))$ in ascending token-ID order; add $t$ to $S$ until all allowed tokens are kept (or $|S| = V_{\max}$ when budgeted).\\
3.\hspace{0.5em}\textbf{Transitive merge closure:} Repeat until fixed point: for every $t \in S$ with $(a,b) = \mathrm{parents}(t) \in M$, add $a, b$ to $S$ (ensuring 100\% BPE reachability; budgeted runs may slightly exceed $V_{\max}$ by required intermediate byte-pair ancestors).\\
4.\hspace{0.5em}\textbf{SIMD alignment:} If $|S| \bmod 256 \neq 0$, append lowest-ID remaining tokens until $|S| \bmod 256 = 0$.\\
5.\hspace{0.5em}\textbf{Remap \& raw-row slice:} Build order-preserving bijection $\pi: S \to \{0,\dots,|S|\!-\!1\}$; filter $M' = \{(a,b) \in M : a,b,\mathrm{merge}(a,b) \in S\}$; remap BOS/EOS/PAD/control IDs via $\pi$; copy raw quantized byte rows of \texttt{token\_embd.weight} indexed by $\pi^{-1}$ with zero dequantization; update metadata and write $\mathcal{M}'$.
\end{minipage}}\end{figure*}

\section{Experimental Setup}

\paragraph{200-Case Deterministic Suite.} To avoid small-sample variance (which masked an 11\% tool-calling drop in our initial 40-case pilot), we constructed a 200-case deterministic suite with \texttt{temperature=0} and \texttt{--reasoning off}: (a) \textbf{100 Tool-Calling Cases}: 44 paired multi-turn Chinese inventory tool-calling dialogues (single-turn, distracting-history, and explicit revision), 20 multi-tool routing cases (10 ZH + 10 EN across 5 tools), 16 negative no-tool cases (8 ZH + 8 EN), and 20 edge-phrasing variations; and (b) \textbf{100 Common Q\&A Cases}: 20 math, 20 logic, 20 factual/CS, 20 extraction/JSON/translation, and 20 coding/SQL tasks. Exploratory multi-architecture sweeps in Tables~\ref{tab:qwen2b} and~\ref{tab:pixel7pro} and Section~\ref{sec:scaling} re-quantize released \texttt{Q4\_K\_M} GGUFs via \texttt{--allow-requantize} (with \texttt{imatrix}), whereas our primary public benchmarks below quantize strictly from BF16/F16.

\paragraph{Public Benchmarks (Controlled BF16/F16 Origin).} To eliminate secondary-requantization and pruning confounds, we convert official HuggingFace \texttt{Qwen/Qwen3.5-2B} BF16 weights to F16 GGUF (3716.8\,MiB), compute a shared 100-chunk \texttt{imatrix} (calibration PPL 11.76; distinct from full 602-chunk test PPL), and evaluate 14 F16-origin variants on an NVIDIA~L4 (24\,GB): unquantized \texttt{F16}, six unpruned baselines (\texttt{Q4\_K\_M}, \texttt{IQ4\_XS}, \texttt{Q4\_0}, \texttt{Q3\_K\_M}, \texttt{IQ3\_M}, \texttt{Q3\_K\_S}), three orthogonally pruned baselines applying \textbf{SLIM-Q}'s -200.8\,MiB \texttt{embd\_q4\_K}+\texttt{zhen} recipe (\texttt{IQ4\_XS}, \texttt{Q4\_0}, \texttt{IQ3\_M}), and both \textbf{SLIM-Q-4M} and \textbf{SLIM-Q-24R} before and after BPE-closure pruning. We evaluate full \texttt{WikiText-2}~\citep{wikitext} (all 602--603 chunks, \texttt{ctx=512}) with PPL and tokenizer-invariant \textbf{bits-per-byte (BPB)} $= (N_{\text{tok}}\log_2 \text{PPL}) / N_{\text{bytes}}$, the first 200 Python function-calling tasks of \texttt{BFCL-v4} (\texttt{simple\_python})~\citep{bfcl}, and stratified 300-item zero-shot \texttt{MMLU}~\citep{mmlu} across 6 subjects. All eight paired control arms (\texttt{F16}, the three pruned baselines, and unpruned/pruned \textbf{SLIM-Q-4M}/\textbf{24R}) log per-item pass/fail arrays in one session for exact two-sided paired McNemar binomial tests alongside Wilson 95\% confidence intervals.

\paragraph{Platforms.} The 200-case suite and desktop CUDA throughput run on an NVIDIA RTX~4060 (\texttt{llama-server}, \texttt{-ngl 99}); F16-origin public benchmarks run on an NVIDIA~L4 (\texttt{llama.cpp} CUDA SM~8.9); desktop CPU throughput on x86\_64 AVX2 (\texttt{llama-bench}, \texttt{-ngl 0 -t 8 -p 256 -n 64}); and on-device mobile evaluation on a Google Pixel~7~Pro (Tensor~G2, ARMv8.2 \texttt{asimddp}, Mali-G710; \texttt{-c 2048 -t 4 -tb 4}). Official HF \texttt{Qwen/Qwen3.5-2B} includes the unused 25th MTP block (\texttt{blk.24}), adding $\sim$32--48\,MiB uniformly across all F16-origin files in Table~\ref{tab:public_f16} relative to deployment builds without \texttt{blk.24} in Tables~\ref{tab:qwen2b} and~\ref{tab:pixel7pro}. Size labels distinguish \texttt{Q4\_K\_M}-origin requantized builds (Tables~\ref{tab:qwen2b}, \ref{tab:pixel7pro}, \ref{tab:pixel7pro_ablation}), BF16/F16-origin builds (Table~\ref{tab:public_f16}), and tensor payloads; \texttt{SLIM-Q-4M}/\texttt{24R} name recipes, not fixed binaries.

\section{Results and Analysis}

\subsection{\texttt{Qwen3.5-2B} on the 200-Case Suite}

\begin{figure*}[t]
\centering
\includegraphics[width=0.92\textwidth]{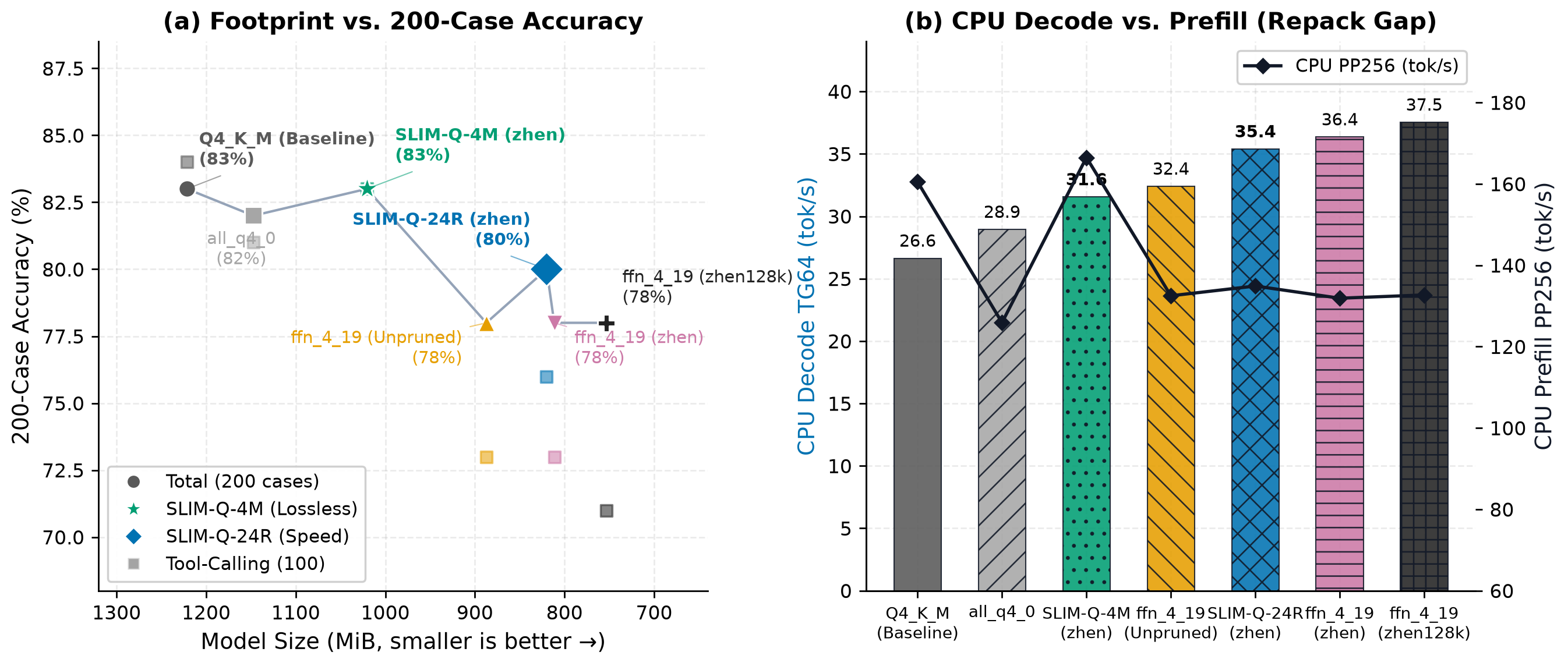}
\caption{\texttt{Qwen3.5-2B} 200-case Pareto frontier and CPU throughput. \textbf{(a)} \textbf{SLIM-Q-4M} cuts footprint by 16.4\% with matching total accuracy (83.0\%), while \textbf{SLIM-Q-24R} reaches 80.0\% at 820.0\,MiB (-32.9\%). \textbf{(b)} Un-repacked \texttt{Q2\_K} layers accelerate memory-bound decode (\texttt{tg64}) but incur a prefill (\texttt{pp256}) penalty relative to repackable \texttt{Q4\_K}.}
\label{fig:qwen2b_pareto}
\end{figure*}

Table~\ref{tab:qwen2b} and Figure~\ref{fig:qwen2b_pareto} summarize our 200-case accuracy and throughput results across \texttt{Qwen3.5-2B} variants.

\begin{table*}[t]
\centering
\resizebox{\textwidth}{!}{%
\begin{tabular}{lrrrrrr}
\toprule
Variant & Size (MiB) & Tool (100) & Q\&A (100) & Total (200) & CPU \texttt{pp256}/\texttt{tg64} & CUDA \texttt{TG} \\
\midrule
\texttt{Q4\_K\_M} (Baseline) & 1221.5 & \textbf{84\%} & 82\% & \textbf{166 (83.0\%)} & 160.5 / 26.64 & 121.6 \\
\texttt{all\_q4km\_embd\_q4\_K-zhen} (\textbf{SLIM-Q-4M}) & \textbf{1020.7 (-16.4\%)} & \textbf{83\%} & \textbf{83\%} & \textbf{166 (83.0\%)} & \textbf{166.5 / 31.56 (+18.5\%)} & 135.5 \\
\texttt{all\_q4\_0} (100\% \texttt{Q4\_0} repack) & 1147.3 (-6.1\%) & 81\% & 83\% & 164 (82.0\%) & 125.9 / 28.95 & 125.5 \\
\texttt{dn\_2\_21\_q2k\_fa\_q4\_0\_embd\_q4\_K-zhen} (\textbf{SLIM-Q-24R}) & \textbf{820.0 (-32.9\%)} & \textbf{76\%} & \textbf{84\%} & \textbf{160 (80.0\%)} & 134.9 / \textbf{35.40 (+32.9\%)} & \textbf{153.1} \\
\texttt{ffn\_4\_19\_q2k\_embd\_q4\_K} (Unpruned) & 887.3 (-27.4\%) & 73\% & 83\% & 156 (78.0\%) & 132.5 / 32.41 & 142.8 \\
\texttt{ffn\_4\_19\_q2k\_embd\_q4\_K-zhen} (ZH+EN) & 811.5 (-33.6\%) & 73\% & 83\% & 156 (78.0\%) & 131.9 / 36.36 & 155.4 \\
\texttt{ffn\_4\_19\_q2k\_embd\_q4\_K-zhen128k} (Top-128k) & 753.5 (-38.3\%) & 71\% & \textbf{85\%} & 156 (78.0\%) & 132.7 / 37.54 & 168.6 \\
\bottomrule
\end{tabular}%
}
\caption{\texttt{Qwen3.5-2B} 200-case accuracy and throughput (tok/s); sizes denote on-disk GGUF file sizes. ZH+EN BPE-closure pruning (248,320 $\to$ 182,528 tokens) preserves exact 200-case pass count (156/200 before and after) while cutting 75.8\,MiB and lifting CPU \texttt{tg64} by +12.2\%.}
\label{tab:qwen2b}
\end{table*}

\paragraph{Failure of \texttt{TQ2\_0}, \texttt{Q1\_0}, and \texttt{IQ2\_XS} on 2B Dense Models.} On our 40-case pilot ($n=40$, 87.5\% baseline), applying \texttt{TQ2\_0} with \texttt{imatrix} to only 4 middle DeltaNet layers (\texttt{10,12,13,14}) collapsed accuracy to 14/40 (35.0\%, 4/20 tool); \texttt{Q1\_0} on those 4 layers scored 11/40 (27.5\%, 3/20 tool); and \texttt{IQ2\_XS} on \texttt{4..19} scored 20/40 (50.0\%, 6/20 tool).

\begin{table*}[t]
\centering
\renewcommand{\arraystretch}{0.94}
\resizebox{\textwidth}{!}{%
\begin{tabular}{lrcrrrr}
\toprule
\texttt{Qwen3.5-2B} Variant (All F16 + \texttt{imatrix}) & Size (MiB) & ARM64 Repack & WT-2 PPL ($\pm$ SE) & Full BPB & \texttt{BFCL-200} [95\% CI] & \texttt{MMLU-300} [95\% CI] \\
\midrule
\texttt{F16} (Unquantized reference, 248K)$^\dagger$ & 3716.8 & --- & \textbf{11.48 $\pm$ 0.08} & \textbf{0.8636} & 141 (70.5\%) [63.8, 76.4] & 116 (38.7\%) [33.3, 44.3] \\
\midrule
\multicolumn{7}{l}{\emph{Unpruned Upstream Baselines (standard 248K} \texttt{Q6\_K} \emph{tied embeddings)}} \\
\texttt{Q4\_K\_M} (Uniform baseline, 248K) & 1261.7 & Yes & \textbf{11.56 $\pm$ 0.08} & \textbf{0.8662} & 85 (42.5\%) [35.9, 49.4] & 115 (38.3\%) [33.0, 44.0] \\
\texttt{IQ4\_XS} (Imatrix codebook, 248K) & 1182.8 & No & 11.64 $\pm$ 0.08 & 0.8687 & 131 (65.5\%) [58.7, 71.7] & 141 (47.0\%) [41.4, 52.7] \\
\texttt{Q4\_0} (Uniform baseline, 248K) & 1181.7 & Yes & 12.40 $\pm$ 0.09 & 0.8911 & 110 (55.0\%) [48.1, 61.7] & 133 (44.3\%) [38.8, 50.0] \\
\texttt{Q3\_K\_M} (Uniform baseline, 248K) & 1086.1 & No & 12.31 $\pm$ 0.09 & 0.8886 & 67 (33.5\%) [27.3, 40.3] & 117 (39.0\%) [33.7, 44.6] \\
\texttt{IQ3\_M} (Imatrix codebook, 248K) & 1045.6 & No & 12.04 $\pm$ 0.08 & 0.8805 & 66 (33.0\%) [26.9, 39.8] & 108 (36.0\%) [30.8, 41.6] \\
\texttt{Q3\_K\_S} (Uniform baseline, 248K) & 997.9 & No & 13.01 $\pm$ 0.10 & 0.9082 & 29 (14.5\%) [10.3, 20.1] & 115 (38.3\%) [33.0, 44.0] \\
\midrule
\multicolumn{7}{l}{\emph{\textbf{SLIM-Q} Orthogonal} \texttt{embd\_q4\_K}+\texttt{zhen} \emph{Pruning (-200.8\,MiB) \& Mixed Tiers (Paired McNemar Session$^\dagger$)}} \\
\textbf{SLIM-Q-4M} (Unpruned, 248K)$^\dagger$ & 1136.7 & Yes & 11.62 $\pm$ 0.08 & 0.8680 & 94 (47.0\%) [40.2, 53.9] & 122 (40.7\%) [35.3, 46.3] \\
\textbf{SLIM-Q-4M} (\texttt{zhen}, 182.5K)$^\dagger$ & 1060.9 & Yes & \textbf{11.61 $\pm$ 0.08} & \textbf{0.8691} & 94 (47.0\%) [40.2, 53.9] & 122 (40.7\%) [35.3, 46.3] \\
\texttt{IQ4\_XS} + \textbf{SLIM-Q-Prune} (182.5K)$^\dagger$ & \textbf{982.0} & No & 11.69 $\pm$ 0.08 & 0.8715 & \textbf{145 (72.5\%) [65.9, 78.2]} & \textbf{139 (46.3\%) [40.8, 52.0]} \\
\texttt{Q4\_0} + \textbf{SLIM-Q-Prune} (182.5K)$^\dagger$ & \textbf{980.9} & \textbf{Yes} & 12.47 $\pm$ 0.09 & 0.8944 & \textbf{126 (63.0\%) [56.1, 69.4]} & 132 (44.0\%) [38.5, 49.7] \\
\textbf{SLIM-Q-24R} (Unpruned, 248K)$^\dagger$ & 927.9 & Partial & 13.51 $\pm$ 0.10 & 0.9214 & 101 (50.5\%) [43.6, 57.4] & 74 (24.7\%) [20.1, 29.8] \\
\textbf{SLIM-Q-24R} (\texttt{zhen}, 182.5K)$^\dagger$ & \textbf{852.1} & Partial & 13.47 $\pm$ 0.10 & 0.9219 & \textbf{101 (50.5\%) [43.6, 57.4]} & 75 (25.0\%) [20.4, 30.2] \\
\texttt{IQ3\_M} + \textbf{SLIM-Q-Prune} (182.5K)$^\dagger$ & \textbf{844.8} & No & 12.13 $\pm$ 0.08 & 0.8847 & 79 (39.5\%) [33.0, 46.4] & 118 (39.3\%) [34.0, 45.0] \\
\bottomrule
\end{tabular}%
}
\caption{Controlled BF16/F16-origin public benchmark evaluation on \texttt{Qwen3.5-2B} (NVIDIA~L4, full 602--603-chunk \texttt{WikiText-2} \texttt{ctx=512}, \texttt{BFCL-200} with 0 runtime exceptions, \texttt{MMLU-300}, \texttt{temperature=0}, \texttt{--reasoning off}; sizes are on-disk GGUF file sizes). Rows marked $^\dagger$ were evaluated in one paired session with per-item bit logging for exact McNemar tests; the 1--4 item drift vs.\ the earlier unpruned-baseline run (\textbf{SLIM-Q-4M}/\textbf{24R} \texttt{zhen} 47.5\%/48.5\% \texttt{BFCL}, 40.3\%/23.7\% \texttt{MMLU}) reflects non-deterministic CUDA reduction order across independent server launches. \texttt{Partial} ARM64 repack denotes repacked \texttt{Q4\_0}/\texttt{Q4\_K} attention/boundary/embeddings with un-repacked \texttt{Q2\_K} interior DeltaNet FFNs.}
\label{tab:public_f16}
\end{table*}

\subsection{Controlled F16-Origin Public Benchmarks: Full \texttt{WikiText-2} (PPL \& BPB), \texttt{BFCL-200}, and \texttt{MMLU-300}}

Table~\ref{tab:public_f16} reports all 14 BF16/F16-origin \texttt{Qwen3.5-2B} configurations---including unquantized \texttt{F16}, unpruned baselines, identically pruned baselines, and unpruned/pruned \textbf{SLIM-Q} tiers---yielding four clear empirical findings:
\begin{enumerate}\setlength{\itemsep}{2pt}
    \item \textbf{Near-Lossless BPE-Closure Pruning (Exact Paired Audits):} Removing 65,792 tokens (248.3K $\to$ 182.5K, -75.8\,MiB) adds one chunk on full \texttt{WikiText-2} (602 $\to$ 603, +0.17\% tokens), shifts BPB by only \textbf{+0.0011} on \textbf{SLIM-Q-4M} (0.8680 $\to$ 0.8691) and \textbf{+0.0005} on \textbf{SLIM-Q-24R} (0.9214 $\to$ 0.9219), and cuts full-corpus L4 evaluation wall time by \textbf{19.2\%--21.2\%} (92.9s $\to$ 73.2s [-21.2\%]; 89.1s $\to$ 72.0s [-19.2\%]). On downstream tasks, pruning produces \textbf{0/300} discordant \texttt{MMLU} items and \textbf{0/200} discordant \texttt{BFCL} items on \textbf{SLIM-Q-4M} (0 discordant pairs; McNemar's test is degenerate/undefined at $b\!=\!c\!=\!0$) and \textbf{1/300} / \textbf{0/200} on \textbf{SLIM-Q-24R} ($p\!=\!1.0$).
    \item \textbf{Orthogonal Composability Unlocks Sub-1\,GiB Downstream Gains Over \texttt{Q4\_K\_M}:} Applying \textbf{SLIM-Q}'s -200.8\,MiB \texttt{embd\_q4\_K}+\texttt{zhen} recipe to \texttt{IQ4\_XS} and \texttt{Q4\_0} adds only +0.0028--+0.0033\,BPB while pushing both below 1\,GiB. Pruned \texttt{IQ4\_XS} (982.0\,MiB, 0.8715\,BPB) reaches \textbf{72.5\%} \texttt{BFCL-200} and \textbf{46.3\%} \texttt{MMLU-300}---with no statistically significant difference detected against unquantized 3.7\,GiB \texttt{F16} on \texttt{BFCL} ($b\!=\!15,c\!=\!11,p\!=\!0.557$) and higher accuracy on \texttt{MMLU} ($b\!=\!40,c\!=\!17,p\!=\!0.0032$), while beating \textbf{SLIM-Q-4M} on \texttt{BFCL} ($p\!=\!4.3\times 10^{-13}$); because \texttt{IQ4\_XS} lacks ARM64 \texttt{CPU\_REPACK} tiles, it is the optimal sub-1\,GiB choice for GPU/Metal or accuracy-first deployments. For ARM64 CPU deployment, fully repackable \texttt{Q4\_0 + SLIM-Q-Prune} (980.9\,MiB) delivers \textbf{63.0\%} \texttt{BFCL-200} (+16.0\,pp over \textbf{SLIM-Q-4M}, McNemar $b\!=\!34,c\!=\!2,p\!=\!1.9\times 10^{-8}$) and 44.0\% \texttt{MMLU-300}, whereas \textbf{SLIM-Q-4M} (1060.9\,MiB) achieves the lowest \emph{pruned} sub-1.15\,GiB perplexity (0.8691\,BPB; unpruned \textbf{SLIM-Q-4M} is 0.8680\,BPB) and retains 83.0\% on the 200-case suite.
    \item \textbf{Perplexity vs.\ Function-Call Accuracy Sensitivity:} Under greedy \texttt{--reasoning off} decoding, all variants complete with 0 server/runtime exceptions (note that the BFCL harness returns \texttt{False} on missing calls, wrong functions/arguments, or JSON parse failures without incrementing the runtime-exception counter), yet \texttt{Q4\_K\_M} (42.5\% \texttt{BFCL}) and \textbf{SLIM-Q-4M} (47.0\%) trail \texttt{F16} (70.5\%, McNemar $p\!=\!1.8\times 10^{-13}$) despite near-identical BPB, whereas \texttt{IQ4\_XS} (72.5\%) and \texttt{Q4\_0} (63.0\%) retain substantially higher exact-match rates. Evaluating BPB, MMLU, and BFCL jointly exposes tool-calling degradation invisible to perplexity alone.
    \item \textbf{Sub-900\,MiB Frontier ($\sim$850\,MiB): Tool Routing vs.\ Factual Recall:} At matched $\sim$850\,MiB size, \textbf{SLIM-Q-24R} (852.1\,MiB, protecting attention/SSM at ARM64-repackable \texttt{Q4\_0}) beats pruned \texttt{IQ3\_M} (844.8\,MiB, no ARM64 repack) by \textbf{+11.0\,pp on \texttt{BFCL-200}} (50.5\% vs.\ 39.5\%, McNemar $b\!=\!42,c\!=\!20,p\!=\!0.0071$) and unpruned \texttt{Q3\_K\_S} (997.9\,MiB) by +36.0\,pp, whereas pruned \texttt{IQ3\_M} avoids FFN 2-bit factual collapse on \texttt{MMLU-300} (39.3\% vs.\ 25.0\%, McNemar $b\!=\!79,c\!=\!36,p\!=\!7.5\times 10^{-5}$; BPB 0.8847 vs.\ 0.9219). Practitioners should thus select pruned \texttt{IQ3\_M} for general sub-900\,MiB Q\&A and \textbf{SLIM-Q-24R} for ARM64 tool-schema routing. The transferable contribution is the zero-dequantization BPE-closure pruning procedure together with the ARM64 repack kernel audit; the mixed-precision tiers are deployment points whose trade-offs depend on the target backend.
\end{enumerate}

\begin{figure*}[t]
\centering
\includegraphics[width=0.82\textwidth]{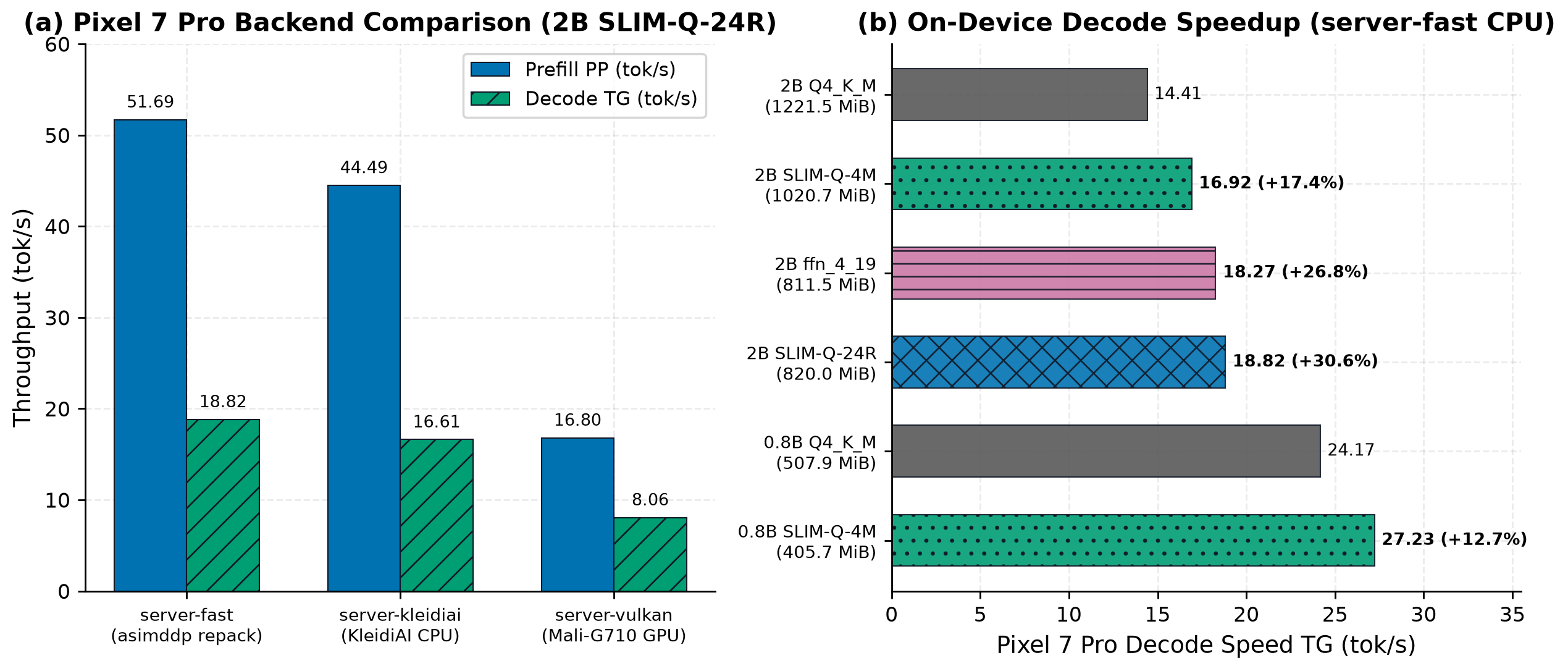}
\caption{Google Pixel~7~Pro (Tensor~G2) real-device evaluation. \textbf{(a)} \texttt{server-fast} (\texttt{asimddp} repack) outperforms \texttt{kleidiai} and \texttt{Mali-G710} Vulkan. \textbf{(b)} \textbf{SLIM-Q} delivers +17.4\% to +30.6\% decode speedups on \texttt{2B} and +12.7\% on \texttt{0.8B}.}
\label{fig:pixel7pro}
\end{figure*}

\begin{figure*}[t]
\centering
\includegraphics[width=0.82\textwidth]{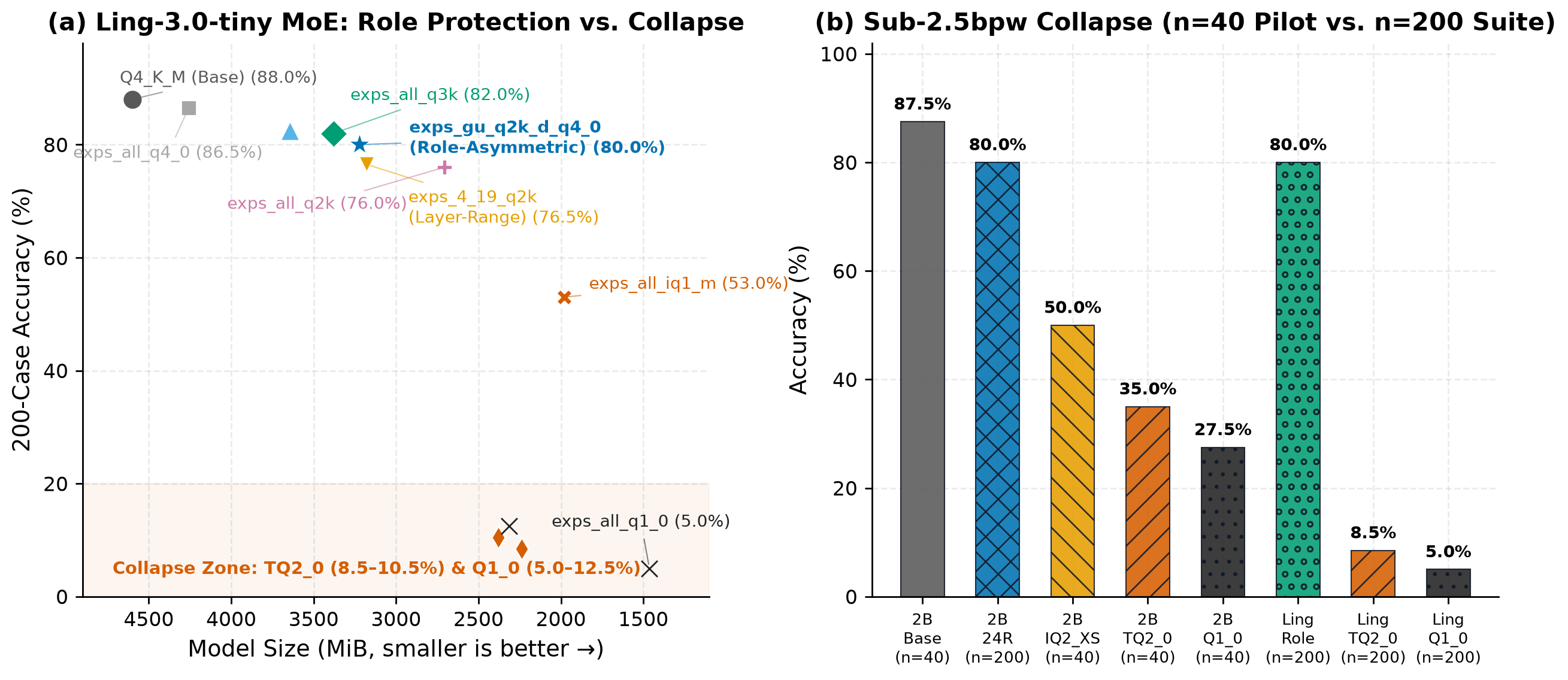}
\caption{\textbf{(a)} \texttt{Ling-3.0-tiny} MoE 200-case accuracy: role-asymmetric protection (\texttt{exps\_gu\_q2k\_d\_q4\_0}, 80.0\%) outperforms layer-range slicing (76.5\%) at $\sim$3.2\,GiB. \textbf{(b)} Sub-2.5\,bpw collapse across 2B dense ($n=40$ pilot vs.\ $n=200$ suite, explicitly labeled) and narrow 512-dim MoEs.}
\label{fig:ling_collapse}
\end{figure*}

\subsection{On-Device Android Validation (Google Pixel~7~Pro)}

Table~\ref{tab:pixel7pro} and Figure~\ref{fig:pixel7pro} report initial end-to-end Pixel~7~Pro runs across CPU repack, KleidiAI, and Vulkan GPU backends. To isolate same-weight \texttt{CPU\_REPACK} (\texttt{--repack 0/1}), vocabulary pruning, and the ARM64-repackable \texttt{Q4\_0 + SLIM-Q-Prune} configuration (which achieved 63.0\% \texttt{BFCL-200} / 44.0\% \texttt{MMLU-300} in Table~\ref{tab:public_f16})---and to measure true runtime \textbf{Peak RSS (\texttt{VmHWM})} and thermal stability---Table~\ref{tab:pixel7pro_ablation} presents a controlled \texttt{llama-bench} sweep on Pixel~7~Pro (\texttt{-t 4 -p 128 -n 64 -r 3}, stable battery temperature 22.5--27.6$^\circ$C), covering both the **complete 2$\times$2 factorial decomposition of original \texttt{Q4\_K\_M}-body \textbf{SLIM-Q-4M}** (\texttt{Base}, \texttt{Prune-only}, \texttt{Embd-only}, \texttt{Both = SLIM-Q-4M}, each at \texttt{r=0/1}) and the ARM64-repackable \texttt{Q4\_0 + SLIM-Q-Prune} and \textbf{SLIM-Q-24R} candidates:
\begin{enumerate}\setlength{\itemsep}{2pt}
    \item \textbf{Same-weight \texttt{CPU\_REPACK} vs.\ \texttt{VmHWM} RAM doubling:} On \texttt{Q4\_K\_M}, enabling runtime \texttt{--repack 1} accelerates \texttt{pp128} by +125.4\% (43.34 $\to$ 97.67\,t/s) but slightly slows \texttt{tg64} (-3.4\%, 15.65 $\to$ 15.12\,t/s) while \emph{nearly doubling} Peak RSS from 1340.2 to \textbf{2549.7\,MiB} because \texttt{mmap} file pages and runtime-repacked heap buffers coexist during loading---directly motivating quantization-time offline static repack (\texttt{\_R4/\!\_R8}) to avoid runtime memory duplication.
    \item \textbf{Complete 2$\times$2 Factorial of Original \texttt{Q4\_K\_M}-Body \textbf{SLIM-Q-4M} (\texttt{r=1}, 22.5--26.1$^\circ$C):} Starting from \texttt{Q4\_K\_M} (1221.5\,MiB on-disk, 15.12\,t/s \texttt{tg64}, 2549.7\,MiB \texttt{VmHWM}), \emph{Prune-only} (\texttt{+zhen}, 1112.6\,MiB) adds \textbf{+8.9\% \texttt{tg64}} (16.47\,t/s) and saves \textbf{232.4\,MiB \texttt{VmHWM}}; \emph{Embd-only} (\texttt{+embd\_q4\_K}, 1090.3\,MiB) adds \textbf{+13.4\% \texttt{tg64}} (17.15\,t/s) and saves \textbf{263.0\,MiB \texttt{VmHWM}}; and \emph{Both} (\textbf{SLIM-Q-4M}, 1014.6\,MiB on-disk, 1007.6\,MiB tensor) composes sub-additively with positive gains from both factors to \textbf{18.05\,t/s \texttt{tg64} (+19.4\%)} and \textbf{2121.2\,MiB \texttt{VmHWM} (-428.5\,MiB, -16.8\%)} while holding \texttt{r=1} prefill flat (98.28 vs.\ 97.67\,t/s; at \texttt{r=0}, \texttt{VmHWM} drops to \textbf{1115.8\,MiB} while prefill shifts -9.9\%, 43.34 $\to$ 39.07\,t/s).
    \item \textbf{\texttt{Q4\_0 + SLIM-Q-Prune} and Custom ARM64 NEON \texttt{Q2\_K} \texttt{CPU\_REPACK} kernel:} Switching the body to \texttt{Q4\_0} with \texttt{embd\_q4\_K} (unpruned, 1011.3\,MiB tensor / 1021.7\,MiB on-disk, \texttt{r1}) jumps \texttt{pp128} to \textbf{127.30\,t/s} (+30.3\% vs.\ \texttt{Q4\_K\_M r1}) and \texttt{tg64} to 19.29\,t/s (+27.6\%); adding BPE pruning (\textbf{\texttt{Q4\_0 + SLIM-Q-Prune}}, 939.0\,MiB tensor / 946.0\,MiB on-disk, \texttt{r1}) shifts \texttt{pp128} by -4.5\% (121.60\,t/s), lifts \texttt{tg64} by \textbf{+5.5\%} (20.35\,t/s), and saves \textbf{166.6\,MiB} \texttt{VmHWM} vs.\ unpruned \texttt{Q4\_0+embd} (totalling +24.5\% prefill, +34.6\% decode, -566.6\,MiB \texttt{VmHWM} vs.\ \texttt{Q4\_K\_M r1}). Finally, our native NEON \texttt{q2\_K\_8x8} kernel boosts \textbf{SLIM-Q-24R} \texttt{pp128} by \textbf{+19.4\%} over stock \texttt{r1} (59.20 $\to$ \textbf{70.66\,t/s}) while trading +190.1\,MiB \texttt{VmHWM} and -10.2\% \texttt{tg64} (21.05 $\to$ 18.91\,t/s).
\end{enumerate}

\begin{table*}[t]
\centering
\resizebox{\textwidth}{!}{%
\begin{tabular}{llrrrrrc}
\toprule
Config (\texttt{Qwen3.5-2B}, \texttt{llama-bench -t 4 -p 128 -n 64 -r 3}) & Kernel / Repack & Tensor (MiB) & \texttt{pp128} (t/s) & \texttt{tg64} (t/s) & Peak \texttt{VmHWM} (MiB) & $\Delta$\texttt{VmHWM} & Batt.\ ($^\circ$C) \\
\midrule
\multicolumn{8}{l}{\emph{Original \texttt{Q4\_K\_M}-Body \textbf{SLIM-Q-4M} 2$\times$2 Factorial Decomposition (Pixel~7~Pro, 22.5--26.1$^\circ$C):}} \\
\texttt{Q4\_K\_M} (Base, no repack / repack) & Stock \texttt{r=0 / r=1} & 1211.1 & 43.34 / 97.67 & 15.65 / 15.12 & 1340.2 / 2549.7 & ref (\texttt{r1}) & 22.5--23.2 \\
\texttt{Q4\_K\_M-zhen} (\textbf{Prune-only}) & Stock \texttt{r=0 / r=1} & 1105.6 & 40.23 / 95.64 & 16.78 / 16.47 & 1214.2 / 2317.3 & -232.4 & 22.9--24.0 \\
\texttt{Q4\_K\_M-embd4k} (\textbf{Embd-only}) & Stock \texttt{r=0 / r=1} & 1079.9 & 39.63 / 99.07 & 16.99 / 17.15 & 1209.2 / 2286.7 & -263.0 & 23.7--25.0 \\
\textbf{SLIM-Q-4M} (\textbf{Both}: \texttt{embd4k+zhen}) & Stock \texttt{r=0 / r=1} & 1007.6 & 39.07 / \textbf{98.28} & 18.17 / \textbf{18.05} & \textbf{1115.8} / 2121.2 & \textbf{-428.5} & 24.8--26.1 \\
\midrule
\multicolumn{8}{l}{\emph{ARM64-Repackable \texttt{Q4\_0} Candidate \& Sub-900\,MiB \textbf{SLIM-Q-24R} + Custom NEON Kernel (24.0--27.6$^\circ$C):}} \\
\texttt{Q4\_0 + embd\_q4\_K} (Unpruned, no repack / repack) & Stock \texttt{r=0 / r=1} & 1011.3 & 46.67 / \textbf{127.30} & 17.25 / 19.29 & 1141.0 / 2149.7 & -399.9 & 24.5--25.6 \\
\textbf{\texttt{Q4\_0 + SLIM-Q-Prune}} (\texttt{zhen}, no repack / repack) & Stock \texttt{r=0 / r=1} & 939.0 & 46.83 / 121.60 & 18.30 / \textbf{20.35} & \textbf{1046.0} / 1983.1 & \textbf{-566.6} & 25.4--26.5 \\
\textbf{SLIM-Q-24R} (\texttt{zhen}, no repack / stock repack) & Stock \texttt{r=0 / r=1} & 804.0 & 41.30 / 59.20 & 19.17 / \textbf{21.05} & \textbf{911.2} / 1524.1 & \textbf{-1025.5} & 26.2--27.5 \\
\textbf{SLIM-Q-24R} (\texttt{zhen}, \textbf{Custom \texttt{Q2\_K} NEON}) & \textbf{NEON \texttt{q2\_K\_8x8}} & 804.0 & \textbf{70.66 $\pm$ 1.63} & 18.91 $\pm$ 0.56 & 1714.2 & -835.4 & 27.2--27.6 \\
\bottomrule
\end{tabular}%
}
\caption{Controlled Pixel~7~Pro (Tensor~G2, \texttt{armv8.2-a+dotprod+fp16}) 2$\times$2 factorial decomposition of original \texttt{Q4\_K\_M}-body \textbf{SLIM-Q-4M} plus \texttt{Q4\_0} and \textbf{SLIM-Q-24R} sweeps with measured Peak RSS (\texttt{VmHWM} via \texttt{/proc/\$pid/status}; $r\!=\!3$ repeats, 5\,s cooldown; sample SD $\le$1.92\,t/s on the 2$\times$2 factorial sweep and up to 3.16\,t/s on \texttt{Q4\_0+embd} \texttt{pp128}). \texttt{Tensor (MiB)} reports \texttt{llama-bench} tensor payload bytes (corresponding on-disk GGUF sizes: 1221.5, 1112.6, 1090.3, 1014.6, 1021.7, 946.0, and 811.0\,MiB; slight size diffs vs.\ Table~\ref{tab:qwen2b} reflect fresh re-quantization).}
\label{tab:pixel7pro_ablation}
\end{table*}

\begin{table*}[t]
\centering
\resizebox{\textwidth}{!}{%
\begin{tabular}{lrrrrr}
\toprule
Model \& Runtime & Size (MiB) & Subset Score & Pixel~7~Pro \texttt{PP} & Pixel~7~Pro \texttt{TG} & Elapsed \\
\midrule
\texttt{2B-Q4\_K\_M} (\texttt{server-fast} CPU, Baseline) & 1221.5 & 10/10 & \textbf{75.25 t/s} & 14.41 t/s & 48.71s \\
\texttt{2B-SLIM-Q-4M} (\texttt{server-fast} CPU) & \textbf{1020.7} & 9/10 & 72.21 t/s & \textbf{16.92 t/s (+17.4\%)} & \textbf{46.39s} \\
\texttt{2B-SLIM-Q-24R} (\texttt{server-fast} CPU) & \textbf{820.0} & 10/10 & 51.69 t/s & \textbf{18.82 t/s (+30.6\%)} & 55.81s \\
\texttt{2B-ffn\_4\_19-zhen} (\texttt{server-fast} CPU) & 811.5 & 10/10 & 49.44 t/s & 18.27 t/s (+26.8\%) & 58.49s \\
\texttt{2B-SLIM-Q-24R} (\texttt{server-kleidiai} CPU) & 820.0 & 10/10 & 44.49 t/s & 16.61 t/s & 64.64s \\
\texttt{2B-SLIM-Q-24R} (\texttt{server-vulkan} Mali-G710) & 820.0 & 10/10 & 16.80 t/s & 8.06 t/s & 142.42s \\
\midrule
\texttt{0.8B-Q4\_K\_M} (\texttt{server-fast} CPU, Baseline) & 507.9 & 10/10 & \textbf{124.61 t/s} & 24.17 t/s & 29.77s \\
\texttt{0.8B-SLIM-Q-4M} (\texttt{server-fast} CPU) & \textbf{405.7} & 10/10 & 120.53 t/s & \textbf{27.23 t/s (+12.7\%)} & \textbf{29.11s} \\
\bottomrule
\end{tabular}%
}
\caption{Pixel~7~Pro real-device latency and functional sanity check (10-case subset, single run without thermal/RSS telemetry; 10/10 vs.\ 9/10 checks functional integrity rather than differentiating accuracy). \texttt{server-fast} (\texttt{asimddp} repack) outperforms \texttt{kleidiai} (+13.3\% TG) and \texttt{vulkan} (2.3$\times$ TG, 3.1$\times$ PP).}
\label{tab:pixel7pro}
\end{table*}

\subsection{Exploratory Scaling Across Five Additional Architectures}
\label{sec:scaling}

\begin{itemize}\setlength{\itemsep}{2pt}
    \item \textbf{\texttt{Qwen3.5-0.8B} Capacity Limit:} On the 200-case suite, \textbf{SLIM-Q-4M} (405.7\,MiB, -20.1\%) retains 66.0\% (62\% tool, 70\% Q\&A) vs.\ \texttt{Q4\_K\_M} 68.0\% with +13.4\% CPU TG. Applying \texttt{Q2\_K}/\texttt{Q3\_K} to 0.8B collapses tool calling even from \texttt{Q8\_0} (40-case pilot: 25/40 from \texttt{Q8\_0} vs.\ 21/40 from \texttt{Q4\_K\_M}, vs.\ 31/40 baseline).
    \item \textbf{\texttt{Router-0.8B} (Fine-Tuned Decision Head):} On 28 routing tasks, compressing the 24-layer backbone (\texttt{Q5\_K\_M} $\to$ \texttt{Q4\_K\_M}), \texttt{token\_embd} (\texttt{Q6\_K} $\to$ \texttt{Q4\_K}), and pruning ZH+EN vocab while preserving \texttt{F32} classification heads shrinks size by \textbf{-26.1\%} (568.3 $\to$ 419.7\,MiB) with \textbf{zero routing loss (23/28)} and lower CPU P50 latency (1648.8 $\to$ 1544.1\,ms).
    \item \textbf{\texttt{LFM3-1.7B} \& \texttt{LFM2.5-8B-A1B}:} \texttt{LFM3-1.7B-Q4\_K\_M} (1048.7\,MiB) scores 167/200 (83.5\%), dropping to 161/200 under \texttt{embd\_q4\_K} (984.2\,MiB) and 153/200 under \texttt{ffn\_4\_19\_q2k} (767.8\,MiB). \texttt{LFM2.5-8B-A1B-Q4\_K\_M} (4916.7\,MiB) shows weak Chinese tool calling (30/100 tool, 77/100 Q\&A).
    \item \textbf{\texttt{Ling-3.0-tiny} (7.9B-A1.3B MoE):} Baseline \texttt{Q4\_K\_M} (4600.4\,MiB) achieves 176/200 (88.0\%). At $\sim$3.2\,GiB (Figure~\ref{fig:ling_collapse}), role-asymmetric \texttt{exps\_gu\_q2k\_d\_q4\_0} (3223.0\,MiB, \textbf{80.0\%}, CPU TG \textbf{43.14\,t/s}, +20.6\%) outperforms layer-range \texttt{exps\_4\_19\_q2k} (3178.0\,MiB, 76.5\%), while \texttt{exps\_all\_q3k} (3378.2\,MiB) reaches 82.0\%. Narrow 512-dim experts still fail under \texttt{TQ2\_0} (8.5--10.5\%) and \texttt{Q1\_0} (5.0--12.5\%).
    \item \textbf{Excluded \texttt{MiniCPM5} Series~\citep{minicpm5}:} \texttt{MiniCPM5-2B} (1489.0\,MiB) and \texttt{1B} (656.2\,MiB) offer little pruning headroom due to compact untied vocabularies (130,560) and depth-accumulated \texttt{Q2\_K} degradation.
\end{itemize}

\subsection{\texttt{ik\_llama.cpp} \& Upstream Offline Static Repack on Pixel~7~Pro}
To test whether quantization-time offline static repack eliminates the 2$\times$ runtime \texttt{VmHWM} penalty observed in Table~\ref{tab:pixel7pro_ablation}, we cross-compiled \texttt{ik\_llama.cpp}~\citep{ikllamacpp} (\texttt{8de58eeb}, which supports \texttt{qwen35}) for Pixel~7~Pro (\texttt{armv8.2-a+dotprod+fp16}) and statically repacked \texttt{Q4\_K\_M}, \texttt{Q4\_0 + SLIM-Q-Prune} (939.0\,MiB), and \textbf{SLIM-Q-24R} (804.0\,MiB) on-device into \texttt{Q4\_K\_R4}, \texttt{Q4\_0\_R8}, and \texttt{Q2\_K\_R4}+\texttt{Q4\_0\_R8} (0.00\,MiB file overhead, 2.2--8.3\,s repack time). Across \texttt{-t 4 -p 128 -n 64 -r 3} (battery 22.7--25.0$^\circ$C), offline static repack \emph{completely eliminates} runtime RAM duplication (\texttt{VmHWM} stays at 1.09--1.11$\times$ on-disk file size vs.\ 1.88--2.11$\times$ in upstream \texttt{llama.cpp}): \texttt{Q4\_K\_R4} jumps \texttt{pp128} by +171.1\% (28.68 $\to$ 77.74\,t/s, \texttt{tg64} 8.97\,t/s) at \textbf{1328.4\,MiB \texttt{VmHWM}} (vs.\ 2549.6\,MiB upstream); \texttt{Q4\_0 + SLIM-Q-Prune} (\texttt{Q4\_0\_R8}) hits 82.31\,t/s \texttt{pp128} and 11.82\,t/s \texttt{tg64} (+14.8\% vs.\ unrepacked) at \textbf{1036.6\,MiB \texttt{VmHWM}} (-946.5\,MiB vs.\ upstream); and \textbf{SLIM-Q-24R} (\texttt{Q2\_K\_R4}+\texttt{Q4\_0\_R8}) reaches \textbf{76.41\,t/s \texttt{pp128}} (matching \texttt{Q4\_K\_R4}'s 77.74\,t/s, closing the prefill gap) and \textbf{12.20\,t/s \texttt{tg64}} (+20.9\% vs.\ unrepacked, +36.0\% vs.\ \texttt{Q4\_K\_R4}) at a true sub-900\,MiB runtime peak of \textbf{899.5\,MiB \texttt{VmHWM}} (-64.7\% vs.\ upstream \texttt{Q4\_K\_M}). While upstream \texttt{llama.cpp} remains faster in absolute \texttt{qwen35} \texttt{tg64} (20.35--21.05 vs.\ 11.82--12.20\,t/s), we implemented \texttt{ik\_llama.cpp}'s offline static repack directly inside upstream \texttt{llama.cpp} ($\sim$100 lines: \texttt{ggml\_backend\_cpu\_repack\_buffer\_from\_ptr} zero-copy \texttt{mmap} + \texttt{llama-static-repack} CLI writing \texttt{general.static\_repack\_arch}/\texttt{tensors} with 0.00\,MiB file overhead). On Pixel~7~Pro (20.8--21.7$^\circ$C), our upstream static-repack prototype achieves \textbf{the best of both worlds}: \texttt{Q4\_K\_M} reaches 99.80\,t/s \texttt{pp128} and 16.06\,t/s \texttt{tg64} at \textbf{1340.5\,MiB \texttt{VmHWM}} (-1209\,MiB vs.\ runtime repack); \textbf{\texttt{Q4\_0 + SLIM-Q-Prune}} (939.0\,MiB) reaches \textbf{136.37\,t/s \texttt{pp128}} (+36.6\% vs.\ \texttt{Q4\_K\_M}, +65.7\% vs.\ \texttt{ik\_llama.cpp}) and \textbf{20.90\,t/s \texttt{tg64}} (+30.1\% vs.\ \texttt{Q4\_K\_M}) at \textbf{1047.4\,MiB \texttt{VmHWM}} (-935.7\,MiB vs.\ runtime repack; -58.9\% vs.\ default \texttt{Q4\_K\_M}); and \textbf{SLIM-Q-24R} (with our NEON \texttt{q2\_K\_8x8} kernel) reaches \textbf{76.66\,t/s \texttt{pp128}} and \textbf{19.96\,t/s \texttt{tg64}} at \textbf{912.5\,MiB \texttt{VmHWM}} (-64.2\% vs.\ default \texttt{Q4\_K\_M}).

\section{Conclusion}
We empirically analyzed tied-embedding compression, script-scoped zero-dequantization BPE-closure pruning, and layer/role-asymmetric quantization for mobile SLMs. Paired audits confirm that \texttt{ZH+EN} BPE-closure pruning is near-lossless (0/500 discordant items on \textbf{SLIM-Q-4M}, $\le$+0.0011\,BPB drift, -19.2\% to -21.2\% GPU wall time) and composes orthogonally with standard quantizers to beat \textbf{SLIM-Q-4M} on public tasks at $\sim$80\,MiB smaller file size: pruned \texttt{IQ4\_XS} (982.0\,MiB) reaches 72.5\% \texttt{BFCL-200} and 46.3\% \texttt{MMLU-300} (no significant difference detected vs.\ 3.7\,GiB \texttt{F16} on \texttt{BFCL}, $p=0.557$; higher on \texttt{MMLU}, $p=0.0032$), and ARM64-repackable pruned \texttt{Q4\_0} (980.9\,MiB) reaches 63.0\% \texttt{BFCL-200} and 44.0\% \texttt{MMLU-300}, whereas \textbf{SLIM-Q-4M} (1060.9\,MiB, no per-layer mixed precision) leads only on \emph{pruned} sub-1.15\,GiB perplexity (0.8691\,BPB; unpruned \textbf{SLIM-Q-4M} is 0.8680\,BPB) with +17.4\% Pixel~7~Pro decode speedup (-4.8\% wall time). At the sub-900\,MiB file-size tier, asymmetric \textbf{SLIM-Q-24R} (852.1\,MiB) beats size-matched pruned \texttt{IQ3\_M} on \texttt{BFCL-200} (+11.0\,pp, $p=0.0071$) while trading ARM64 prefill (-31.3\%, +14.6\% short-decode wall time) and factual \texttt{MMLU} (25.0\% vs.\ 39.3\%).

\section*{Limitations}
Our study has five remaining limitations. First, while Table~\ref{tab:public_f16} quantizes all 14 configurations strictly from BF16/F16, Tables~\ref{tab:qwen2b}, \ref{tab:pixel7pro}, and~\ref{tab:pixel7pro_ablation} and Section~\ref{sec:scaling} re-quantized released \texttt{Q4\_K\_M} GGUFs via \texttt{--allow-requantize}, we did not run the 200-case private suite on pruned \texttt{IQ4\_XS}/\texttt{Q4\_0}, and direct comparison against non-GGUF GPU schemes (AWQ/GPTQ/SpinQuant) remains future work. Second, while Table~\ref{tab:pixel7pro_ablation} isolates \texttt{prune-only}, \texttt{Q4\_0+embd}, \texttt{repack 0/1}, and Peak \texttt{VmHWM} RSS on Pixel~7~Pro ($r\!=\!3$, 24.0--27.6$^\circ$C), Table~\ref{tab:pixel7pro}'s 10-case end-to-end check is a single-run functional sanity check and iOS Metal profiling is left for future work. Third, \textbf{SLIM-Q-24R} trades factual \texttt{MMLU} (25.0\% vs.\ 39.3\% for pruned \texttt{IQ3\_M}); on Pixel~7~Pro, our custom upstream ARM64 NEON \texttt{q2\_K\_8x8} kernel improves \texttt{pp128} by +19.4\% (59.20 $\to$ 70.66\,t/s) at the cost of -10.2\% \texttt{tg64}, while \texttt{ik\_llama.cpp}'s offline static \texttt{Q2\_K\_R4} closes the \texttt{pp128} gap at 899.5\,MiB \texttt{VmHWM} but currently trails upstream \texttt{llama.cpp} in absolute \texttt{qwen35} \texttt{tg64} (12.20 vs.\ 21.05\,t/s). Script-scoped pruning also causes byte-fallback token inflation on non-\texttt{ZH+EN} languages. Fourth, Holm--Bonferroni across the seven public-benchmark McNemar tests leaves all significant contrasts significant (largest adjusted $p\!=\!0.0142$), and the 200-case suite and \texttt{BFCL-200} are complementary protocols rather than interchangeable. Fifth, Table~\ref{tab:public_f16} pairs items within one launch; 1--4 item drift across launches warrants repeated-launch confirmation for borderline contrasts.

\section*{Ethics Statement}
Compressing open-weight SLMs for on-device execution lowers inference energy consumption and enables private, offline processing without sending user prompts to cloud servers. All experiments use public checkpoints, public benchmarks (\texttt{WikiText-2}, \texttt{BFCL-v4}, \texttt{MMLU}), or synthetic non-personal queries with no human subjects.

\section*{AI Assistance Disclosure}
Large language model assistants aided with Python evaluation scripting, plot formatting, and LaTeX copy-editing under author supervision; all quantization recipes, kernel source audits, Pixel~7~Pro measurements, and statistical claims were run and verified directly by the authors.

\bibliography{references}

\end{document}